\documentclass[11pt]{article}
\usepackage[final]{acl}
\usepackage{fontspec}
\newfontfamily\glossfont{CharisSIL}[Extension=.ttf,UprightFont=*-Regular,BoldFont=*-Bold,ItalicFont=*-Italic,BoldItalicFont=*-BoldItalic]
\usepackage{microtype}
\usepackage{booktabs}
\usepackage{tabularx}
\usepackage{xcolor}
\usepackage{fancyvrb}
\usepackage{tikz}
\usepackage{fontawesome5}
\usepackage{tablefootnote}
\usepackage{graphicx}
\usepackage{gb4e}
\noautomath %
\usetikzlibrary{positioning,arrows.meta,fit,shapes.geometric,calc}
\newcommand{\g}[1]{{\glossfont\small #1}}
\newcommand{\gf}[1]{{\glossfont #1}}

\title{{\gf{Гущыӏэзэдэбгощыкӏуитӏу}}\thanks{Listed as \texttt{malper} in the official results.} at the Field Matters 2027 Shared Task:\\
Agentic Glossing with Intuition and Lookup}
\author{Morris Alper \\
  University of Miami \\
  \texttt{malper@miami.edu} \And
  Samopriya Basu \\
  Carleton University \\
  \texttt{basusamapriya@gmail.com}}

\begin{document}
\maketitle

\begin{abstract}
To produce interlinear glossed text, a standard format in language documentation, linguists typically use both intuition for the language and lookups in existing documentation. Automatic glossing models, however, mostly rely on only one of these two sources of information. For the Field Matters 2027 shared task, we built an open-weight LLM agent that does both through tool use: it searches the training corpus with string matching and learned retrieval (lookup), and calls a fine-tuned sequence-to-sequence glosser (intuition). On the main track it reaches a test morpheme error rate of .201, third of twelve teams, and makes fewer errors than the sequence-to-sequence glosser alone on all five languages. For the other tracks, whose languages mostly lack training data, we use a single-prompt RAG system. Our analysis shows that corpus search mainly improves stem glosses while the fine-tuned sequence-to-sequence model improves grammatical labels. A linguist's analysis also shows that some gold glosses are themselves wrong or inconsistent, so a correct prediction can count as an error. Overall, our results suggest that glossing systems, like documentary linguists, benefit from combining intuition and lookup.
\end{abstract}

\begin{figure*}[t]\centering
\resizebox{\textwidth}{!}{%
\begin{tikzpicture}[font=\small, >={Stealth[length=1.8mm]},
  ent/.style={draw=blue!50, fill=blue!8, rounded corners=1.5pt, inner sep=2.5pt},
  model/.style={draw=orange!70!black, fill=orange!15, rounded corners=3pt, inner sep=4pt, align=center, font=\small\bfseries},
  res/.style={draw=black!60, rounded corners=1.5pt, inner sep=3pt, fill=white},
  ttl/.style={font=\normalsize\bfseries, anchor=west}]
\begin{scope}
\node[ttl] at (-2.15,2.25) {(a) Intuition: PolyGloss};
\node[res] (in1) at (0,1.68) {\gf{Зун фенавай \textbf{Дербентдиз}}};
\node[model, trapezium, trapezium angle=70, minimum width=2.4cm, minimum height=1.25cm, shape border rotate=180, align=center] (m1) at (0.35,0.1) {\color{orange!70!black}\huge\faCogs};
\node[text=black!40, font=\Large] (corp) at (-1.65,0.1) {\faCopy[regular]};
\node[text=black!50, font=\footnotesize, align=center, below=0pt of corp] {training\\data};
\draw[->, dashed, black!40, thick] (corp.east) -- ([xshift=1.5mm]m1.west);
\draw[->] (in1.south -| m1.north) -- (m1.north);
\node[res] (o0) at (0,-1.85) {\textbf{Derbent.in-OBL-DAT}};
\draw[->] (m1.south) -- (m1.south |- o0.north);
\end{scope}
\begin{scope}[xshift=4.95cm]
\node[ttl] at (-2.6,2.25) {(b) Lookup: CWoMP};
\fill[blue!4] (0,0.35) ellipse (2.6 and 1.55);
\node[star, star points=5, fill=black, inner sep=1.5pt] (q) at (0.45,0.7) {};
\node[ent] (e1) at (-1.0,1.4) {\gf{Дербентда} Derbent.in};
\node[ent] (e2) at (0.35,-0.45) {\gf{ди} OBL};
\node[ent] (e3) at (1.75,0.75) {\gf{з} DAT};
\node[ent, draw=black!25, fill=black!4, text=black!50] (e4) at (-1.75,-0.3) {\gf{дерт} grief};
\foreach \e in {e1,e2,e3} \draw[dashed, black!45] (q) -- (\e);
\node[below=1pt of q, fill=blue!4, inner sep=1pt] {\gf{\textbf{Дербентдиз}}};
\node[res] (o1) at (0,-1.85) {\textbf{Derbent.in-OBL-DAT}};
\draw[->, orange!70!black, thick] (-0.82,0|-e1.south) -- (-0.82,0|-o1.north);
\draw[->, orange!70!black, thick] (e2.south) -- (e2.south|-o1.north);
\draw[->, orange!70!black, thick] (e3.south) -- (0.82,0|-o1.north);
\end{scope}
\begin{scope}[xshift=10.7cm]
\node[ttl] at (-2.7,2.25) {(c) Both: LLM agent (ours)};
\node[res] (in3) at (0,1.68) {\gf{Зун фенавай \textbf{Дербентдиз}}};
\node[model] (llm) at (0,0.9) {\faRobot\ LLM agent\ {\color{black!55}\small\faRedo}};
\draw[->] (in3) -- (llm);
\node[minimum width=1.0cm, minimum height=0.75cm] (t2) at (0,-0.45) {};
\fill[blue!8, draw=blue!50] (t2) ellipse (0.48 and 0.3);
\node[star, star points=5, fill=black, inner sep=0.9pt] at ([xshift=-1pt]t2.center) {};
\foreach \x/\y in {-0.28/0.1, 0.25/0.12, 0.22/-0.13, -0.2/-0.14} \fill[blue!55] ($(t2.center)+(\x,\y)$) circle (1.3pt);
\node[text=blue!55, font=\LARGE, minimum size=0.75cm] (t3) at (-1.75,-0.45) {\faSearch};
\node[text=orange!70!black, font=\LARGE, minimum size=0.75cm] (t4) at (1.75,-0.45) {\faCogs};
\foreach \t/\lab/\dx in {t3/lookup/-6, t2/CWoMP/0, t4/PolyGloss/6} {
  \node[font=\footnotesize, anchor=base] at (\t.center |- 0,-1.15) {\lab};
  \draw[<->] ([xshift=\dx mm]llm.south) -- (\t.north);
}
\node[res] (o3) at (0,-1.85) {\textbf{Derbent.in-OBL-DAT}};
\draw[->] (llm.east) -| (3.1,0) |- (o3.east);
\end{scope}
\end{tikzpicture}}
\caption{Three strategies for glossing, shown on one Lezgi word. \textcolor{blue!70}{Blue}: what is retrieved from the training data. \textcolor{orange!70!black}{Orange}: what produces a gloss. (a) PolyGloss, a sequence-to-sequence glosser fine-tuned on the training data, glosses from memorized knowledge (intuition). (b) CWoMP embeds the word and retrieves nearby morphemes, combined into a gloss (lookup). (c) Our system: An LLM agent calls corpus lookups, CWoMP and PolyGloss dynamically to assemble evidence for its prediction (Figure~\ref{fig:trace}).}
\label{fig:design}
\end{figure*}
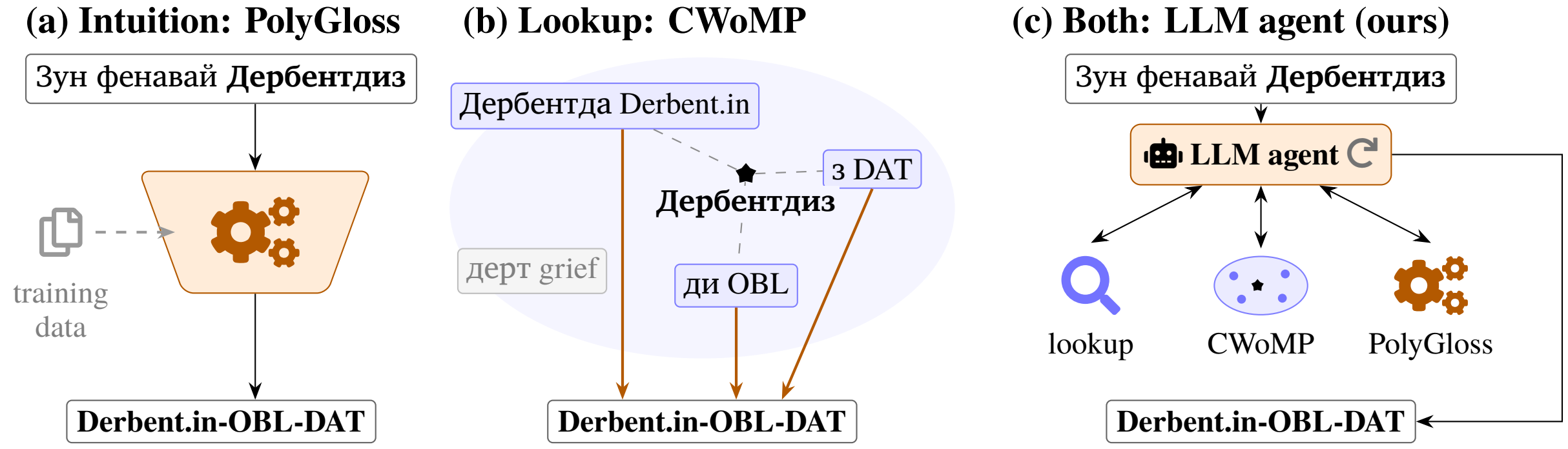

\section{Introduction}
\emph{Interlinear glossed text} is a standard format in language documentation \citep{seifart2018language}. It aligns parallel lines, typically the text segmented into morphemes, a label for each morpheme, and a translation, as in this Lezgi example:\footnote{Drawn from the Field Matters 2027 shared-task data.}
\begin{small}
\begin{exe}
  \ex
  \glll \gf{Зун} \gf{фенавай} \gf{Дербентдиз} \\
  \gf{зун} \gf{фин-нва-й} \gf{Дербентда-ди-з} \\
  1\textsc{sg.abs} go-\textsc{perf-ptp} Derbent.in-\textsc{obl-dat} \\
  \glt `I had gone to Derbent'
  \label{ex:lezgi}
\end{exe}
\end{small}

\noindent Glossing by hand is laborious, which has motivated work on automatic glossing \citep[e.g.,][]{moeller-hulden-2018-automatic,ginn2023findings}. However, for low-resource and endangered languages, glossed data are scarce, from single examples to a few thousand sentences. While standard NLP methods often need large amounts of training data, glossing systems must work under conditions like those of linguists piecing together a language's structure from a few examples.

Documentary linguists gloss by combining intuition, from having learned the language to some degree, with lookup in the documentation (glossed texts, dictionaries, grammars), guided by general reasoning about how languages work and what to check next. Existing methods mostly use one or the other (Figure~\ref{fig:design}). Fine-tuned sequence-to-sequence models such as GlossLM and PolyGloss \citep{ginn2024glosslm,ginn2026massively} rely on knowledge memorized in multilingual pretraining and language-specific fine-tuning; like human learners, they learn patterns but may not remember items seen only a few times. Retrieval-based systems look such items up instead: CWoMP \citep{alper2026cwomp} builds glosses from morphemes retrieved from the corpus, and systems based on retrieval-augmented generation \citep[RAG;][]{lewis2020retrievalaugmented} add dictionary entries, grammar passages and glossed examples to an LLM's prompt \citep{shandilya2024boosting,elsner2025prompt,liang2026hybrid,almendra2026resources}. In these systems, however, each search is fixed in advance, and they do not use the patterns that a fine-tuned sequence-to-sequence model learns from the whole corpus.

LLM agents, which plan in text and call tools in a loop \citep{wei2022chainofthought,yao2022react,schick2023toolformer,yang2024sweagent}, have become widely used for multi-step tasks such as software engineering. This approach matches how documentary linguists work: our agent uses the LLM's reasoning to decide when to call a sequence-to-sequence glosser (PolyGloss), for intuition, and retrieval tools, including CWoMP, for lookup. It writes out its reasoning as it calls the tools (Figure~\ref{fig:trace}), so users can audit its decisions.

On the main track of the Field Matters 2027 shared task, five languages with small glossed corpora, our agent reaches a test morpheme error rate (MER) of .201, third of twelve teams, with fewer errors than its sequence-to-sequence glosser alone on every language. For the other two tracks, whose languages mostly lack training data, we use a simpler RAG system that gives the same LLM all available information in one prompt (\S\ref{sec:allsources}). Our analysis (\S\ref{sec:analysis}) shows that corpus search mainly helps with the meaning of stems, while the sequence-to-sequence glosser improves grammatical labels, which depend on patterns over many examples. A linguist's analysis also shows that some gold glosses are themselves wrong or inconsistent, so a correct prediction can count as an error (\S\ref{sec:expert}, Appendix~\ref{sec:bylang}).

\section{Task and data}
\label{sec:task}
\begin{table}[t]\centering\small
\begin{tabular}{@{}lrrr@{}}
\toprule
Language & Train & Dev & Test \\
\midrule
\multicolumn{4}{@{}l}{\textit{\texttt{existing\_set}}} \\
Gitksan & 72 & 42 & 37 \\
Lezgi & 623 & 51 & 53 \\
Natugu & 786 & 99 & 99 \\
Nyangbo & 1,214 & 225 & 248 \\
Ainu & 5,274 & 214 & 588 \\
\midrule
\multicolumn{4}{@{}l}{\textit{\texttt{new\_set}}} \\
Japhug & 2,859 & 720 & 271 \\
Tsou & -- & 18 & 194 \\
Amis & -- & 10 & 174 \\
Even & -- & 2 & 102 \\
Mukri & -- & 2 & 40 \\
\midrule
\multicolumn{4}{@{}l}{\textit{\texttt{surprise}}} \\
Sakha & -- & 2 & 44 \\
Shughni & -- & 2 & 150 \\
\bottomrule
\end{tabular}
\caption{Sentences per split in the Field Matters 2027 shared-task data, by track. --: none.}
\label{tab:data}
\end{table}

The input is a sentence and (except for Nyangbo) a translation; the output is a gloss for every morpheme. In example~\ref{ex:lezgi}, the input is the first line (\gf{Зун} \dots) and the translation (`I had gone \dots'), and the output is the third line (1\textsc{sg.abs} \dots). Stems are mostly glossed with English words (\emph{go}, \emph{Derbent.in}) and grammatical morphemes with labels (\textsc{perf}, \textsc{obl}, \textsc{dat}), following the conventions of each source corpus. Systems are ranked by morpheme error rate (MER), computed by the organizers' scorer:\footnote{\url{https://github.com/field-matters/ST2027}} the edit distance (in morpheme units) between the predicted and gold gloss sequences, divided by the number of gold morphemes. A track's score is the mean MER over its languages.

The shared task\footnote{\url{https://field-matters.github.io/sharedtask2027}} has three tracks (Table~\ref{tab:data}). The main track, \texttt{existing\_set}, has five languages\footnote{The official results list these languages as Gitxsan, Lezgian, Nat\"ugu, Nyangbo and Hokkaido Ainu.} with training data from the SIGMORPHON 2023 shared task \citep{ginn2023findings} and, for Ainu, the Glossed Audio Corpus of Ainu Folklore \citep{nakagawa2024ainu}.\footnote{The shared task removed test sentences that also occurred in the training data, so scores are not comparable with earlier work using the SIGMORPHON 2023 datasets.} The \texttt{new\_set} and \texttt{surprise} languages have little or no glossed data.
 We develop and tune all systems on dev; only the choice of the main \texttt{existing\_set} run among our uploads came after seeing test scores (Limitations).

\section{Method}
We use an LLM agent for \texttt{existing\_set} (\S\ref{sec:agent}). Since its fine-tuned tools are incompatible with languages without training data, the \texttt{new\_set} and \texttt{surprise} languages instead use a single-prompt RAG system (\S\ref{sec:allsources}). Further implementation details are given in Appendix~\ref{app:systems}.

\subsection{The agent}
\label{sec:agent}
For \texttt{existing\_set}, our system is an LLM agent: an open-weight LLM (Qwen3.8-27B) that calls tools to gather evidence for glossing a sentence. Its initial prompt provides the input sentence, its translation (when available), and the five training sentences most similar to it (by character n-gram TF-IDF), which show the corpus's conventions and often contain the same or similar words. It may call the following tools:
\begin{itemize}\itemsep0pt
\item String lookups in the training corpus: \textbf{\texttt{lookup\_word()}}, how a word is segmented and glossed, or similar words if it is not found; \textbf{\texttt{lookup\_morpheme()}}, all glosses of a morpheme; \textbf{\texttt{lookup\_gloss()}}, all morphemes with a given gloss; and \textbf{\texttt{lookup\_examples()}}, corpus sentences containing a string.
\item \textbf{\texttt{cwomp()}}: learned retrieval of likely matching (morpheme, gloss) pairs for a word, using CWoMP's trained retriever.
\item \textbf{\texttt{polygloss()}}: the three best analyses of the sentence from the fine-tuned sequence-to-sequence glosser PolyGloss-FT (\S\ref{sec:baselines}).
\end{itemize}

In each round, the agent writes any number of tool calls and may write its reasoning. After six rounds, or when the agent decides to terminate, it outputs its predicted segmentation and gloss. Light rule-based postprocessing is applied to outputs. Figure~\ref{fig:trace} shows an abridged example: the agent calls PolyGloss-FT, whose output includes an incorrect label, checks this label against the corpus with lookup tools, and corrects it.

\begin{figure}[t]
\begin{Verbatim}[fontsize=\footnotesize, frame=single, commandchars=\\\{\}]
Target: Зун | фенавай | Дербентдиз
        `I had gone to Derbent'
\textbf{CALL} lookup_word("Дербентдиз")
 not attested. Similar:
 дербентдин = Derbent.in-OBL-GEN;
 дербентда = Derbent.in-INESS; ...
\textbf{CALL} cwomp("Дербентдиз")
 top morphemes: Дербентда Derbent.in (.69);
 ди OBL (.53); дерт grief (.51);
 ди DIR (.50); з DAT (.48) ...
\textbf{CALL} polygloss(...)
 1: 1sg.abs go-PERF-PTP Derbent.in-DIR-DAT
\textbf{CALL} lookup_morpheme("ди")
 "ди": ERG (x276); OBL (x128); DIR (x95);
 SBST (x26)
\textbf{CALL} lookup_examples("Дербентда-ди-н")
 ... Дербентда-ди-н = Derbent.in-OBL-GEN ...
The corpus consistently uses "OBL" for -ди-
in Дербентда-ди-... forms. PolyGloss's
"DIR" is a less reliable variant.
\textbf{FINAL} 1sg.abs | go-PERF-PTP |
      Derbent.in-OBL-DAT
\end{Verbatim}
\caption{An agent trace (Lezgi dev, abridged; tool names as in \S\ref{sec:agent}). The word \gf{Дербентдиз} is not found in the corpus. \texttt{cwomp} returns candidate morphemes, including competing labels for \g{ди} (\textsc{obl}, \textsc{dir}); PolyGloss-FT (\texttt{polygloss}) picks \textsc{dir}, but the morpheme and example lookups then show that this stem takes \textsc{obl} in the corpus, so the agent outputs \textsc{obl} in its final gloss.}
\label{fig:trace}
\end{figure}

\subsection{RAG-LLM}
\label{sec:allsources}
For the \texttt{new\_set} and \texttt{surprise} languages, we use a simpler retrieval-augmented system, which we call RAG-LLM. This prompts the open-weight LLM (Qwen3.8-27B) once per sentence with all available information; the LLM then directly outputs the segmentation and gloss. Besides the input sentence and its translation, the prompt includes glossed example sentences from the same corpus (all released dev sentences of the language, or for Japhug, the 20 most similar training sentences); the analyses of each word wherever it occurs in permitted glossed data (the shared-task data and the PolyGloss corpus); the three sentences before and after it in the same data split, unglossed (the dev and test sets are continuous stories); and a one-page grammar sheet written by a closed LLM \citep[cf.][]{tanzer2023benchmark} (Appendix~\ref{app:licenses}). Light rule-based postprocessing is applied to outputs.

\section{Results}
\subsection{Main track (\texttt{existing\_set})}
\label{sec:baselines}
\begin{table}[t]\centering\small
{\setlength{\tabcolsep}{1.9pt}\begin{tabular}{@{}lrrrrrr@{\hspace{4pt}}r@{}}
\toprule
& \multicolumn{6}{c}{Test} & Dev \\
\cmidrule(lr){2-7}\cmidrule(l){8-8}
System & Git & Lez & Ntu & Nyb & Ain & Mean & Mean \\
\midrule
PolyGloss$^\dagger$ & .615 & .379 & .228 & .227 & .254 & .341 & .247 \\
PolyGloss-FT$^\dagger$ & .498 & .308 & .123 & .201 & .101 & .246 & .180 \\
CWoMP$^\dagger$ & .690 & .315 & .155 & .212 & .201 & .315 & .331 \\
RAG-PolyGloss-FT & .515 & .296 & .118 & .189 & .087 & .241 & .172 \\
\midrule
Agent & \textbf{.452} & \textbf{.225} & .095 & \textbf{.157} & \textbf{.076} & \textbf{.201} & \textbf{.171} \\
\quad lookup only$^\dagger$ & .482 & .241 & \textbf{.091} & .196 & .093 & .221 & .247 \\
\midrule
Best team & .277 & .196 & .082 & .161 & .073 & .158 & -- \\
\bottomrule
\end{tabular}}
\caption{\texttt{existing\_set} MER ($\downarrow$): test per language (Gitksan, Lezgi, Natugu, Nyangbo, Ainu) and mean; dev mean. Lowest per column in \textbf{bold}, excluding the best team. Best team: the top-ranked run in the official results. $^\dagger$Test scored by us (Appendix~\ref{app:submitted}).}
\label{tab:compact}
\end{table}

On the main track, we compare our agent (\S\ref{sec:agent}) with four baselines that we ran ourselves (Table~\ref{tab:compact}). PolyGloss \citep{ginn2026massively}, a multilingual glossing model (ByT5), and PolyGloss-FT, PolyGloss fine-tuned on our training sets, only use knowledge memorized during training (Figure~\ref{fig:design}a). CWoMP \citep{alper2026cwomp} instead builds each gloss from (morpheme, gloss) pairs retrieved from the corpus (Figure~\ref{fig:design}b). RAG-PolyGloss-FT is PolyGloss-FT with the corpus analyses of each word or similar words added to its input (Appendix~\ref{app:systems}). Agent (lookup only) is our agent without the \textbf{polygloss()} tool.

In the official shared-task ranking, our agent placed third of twelve teams, with a test MER of .201 (the best team scored .158).\footnote{Our tables show our own systems, the best team (Tables~\ref{tab:compact} and~\ref{tab:newset}) and the organizers' baseline (Table~\ref{tab:newset}). All teams' scores are in the organizers' repository: \url{https://github.com/field-matters/ST2027}.} Compared to our baselines (Table~\ref{tab:compact}), it has the lowest test MER, and it makes fewer errors than PolyGloss-FT and RAG-PolyGloss-FT on all five languages, suggesting that the LLM agent's dynamic tool calling is advantageous.
On dev, the difference from PolyGloss-FT is within noise.\footnote{95\% CI $[-.020, +.002]$, paired bootstrap; per-language scores in Table~\ref{tab:devlang}.}
The lookup-only variant makes more errors overall, showing the benefit of combining lookup with intuition (the \textbf{polygloss()} tool).

The agent is least accurate on morphemes whose glosses are absent from the training data (analyzed in \S\ref{sec:retrieval}). On test, it is within .03 of the best team on four languages, but far behind on Gitksan (.452 vs.\ .277), which has only 72 training sentences. About a fifth of the Gitksan test morphemes have glosses found neither in the training data nor in the translation.

\subsection{\texttt{new\_set} and \texttt{surprise}}
\label{sec:newset}
\begin{table}[t]\centering\small
{\setlength{\aboverulesep}{0pt}\setlength{\belowrulesep}{0pt}\renewcommand{\arraystretch}{1.2}\setlength{\tabcolsep}{8pt}\begin{tabular}{@{}lcc|c@{}}
\toprule
Language & Baseline & RAG-LLM & Best team \\
\midrule
\multicolumn{3}{@{}l|}{\textit{\texttt{new\_set}}} & \\
Japhug & \textbf{.216} & .248 & .180 \\
Tsou & .960 & \textbf{.388} & .272 \\
Amis & .788 & \textbf{.400} & .240 \\
Even & .707 & \textbf{.704} & .341 \\
Mukri & .747 & \textbf{.577} & .322 \\
\quad Mean & .683 & \textbf{.464} & .271 \\
\midrule
\multicolumn{3}{@{}l|}{\textit{\texttt{surprise}}} & \\
Sakha & -- & .464 & .388 \\
Shughni & -- & .693 & .384 \\
\quad Mean & -- & .578 & .386 \\
\bottomrule
\end{tabular}}
\caption{Official test MER ($\downarrow$) on \texttt{new\_set} and \texttt{surprise}. Baseline: the organizers' baseline (none for \texttt{surprise}). Best team: the top-ranked run in each track. Lower of baseline and RAG-LLM in \textbf{bold}.}
\label{tab:newset}
\end{table}

On the \texttt{new\_set} and \texttt{surprise} languages, most of which have almost no glossed data (Table~\ref{tab:data}), we use RAG-LLM (\S\ref{sec:allsources}). In the official ranking, it placed sixth of thirteen teams on \texttt{new\_set} (.464; best team: .271) and sixth of nine on \texttt{surprise} (.578; best team: .386). Table~\ref{tab:newset} shows test scores per language, and Table~\ref{tab:newsetdev} (Appendix~\ref{app:submitted}) shows dev scores.

RAG-LLM makes far fewer errors than the organizers' baseline on Tsou, Amis and Mukri, and about as many on Even. It makes more errors on Japhug, the only one of these languages with a training set (2,859 sentences). An earlier run of ours, based on PolyGloss fine-tuned on this training set, did better there (.198 vs.\ .248).\footnote{We submitted RAG-LLM as the main run for all \texttt{new\_set} languages to keep one system.} This suggests that prompting an LLM is useful when there are only a few glossed sentences (2--18 for the other languages), while fine-tuning is better when thousands are available.

\section{Analysis}
\label{sec:analysis}
To gain insight into our agent's performance and the remaining gaps in automatic glossing, we analyze errors on the \texttt{existing\_set} languages, on dev unless we say otherwise.

\subsection{What lookup and intuition contribute}
\label{sec:retrieval}
\begin{table}[t]\centering\small
\begin{tabular}{@{}lrrrr@{}}
\toprule
& \multicolumn{2}{c}{Stems} & \multicolumn{2}{c}{Gram. labels} \\
\cmidrule(lr){2-3}\cmidrule(l){4-5}
System & Dev & Test & Dev & Test \\
\midrule
PolyGloss & .275 & .372 & .248 & .340 \\
PolyGloss-FT & .206 & .302 & \textbf{.170} & .228 \\
CWoMP & .366 & .373 & .370 & .331 \\
RAG-PolyGloss-FT & \textbf{.177} & .267 & .187 & .253 \\
\midrule
Agent & .183 & \textbf{.250} & .198 & \textbf{.205} \\
\quad lookup only & .243 & .260 & .307 & .238 \\
\bottomrule
\end{tabular}
\caption{Error rate ($\downarrow$) on stems and on grammatical morphemes, averaged over the five \texttt{existing\_set} languages. Test scored by us (Appendix~\ref{app:submitted}). Best per column in \textbf{bold}.}
\label{tab:split}
\end{table}

\begin{table}[t]\centering\small
{\setlength{\tabcolsep}{5pt}\begin{tabular}{@{}lrcc@{}}
\toprule
Gold morpheme & $n$ & PolyGloss-FT & Agent \\
\midrule
\multicolumn{4}{@{}l}{\textit{Stems}} \\
Gloss seen & 2,767 & .857 & \textbf{.883} \\
Unseen, in transl. & 147 & \textbf{.626} & .605 \\
Unseen, not in transl. & 165 & \textbf{.218} & .158 \\
\midrule
\multicolumn{4}{@{}l}{\textit{Grammatical morphemes}} \\
Form has one label & 582 & \textbf{.895} & .888 \\
Form has 2+ labels & 2,195 & \textbf{.863} & .831 \\
Form unseen & 85 & \textbf{.541} & .471 \\
\bottomrule
\end{tabular}}
\caption{Accuracy ($\uparrow$) on \texttt{existing\_set} dev morphemes. Stems are grouped by whether their gloss occurs in the training data or, if not, has a word that occurs verbatim in the translation; grammatical morphemes by how many labels their form has in the training data. All morphemes of a word count as wrong if their number is wrong.}
\label{tab:knowledge}
\end{table}

\paragraph{Stems vs.\ grammatical morphemes.} We heuristically split errors into those on stems and those on grammatical morphemes, based on letter case in the gloss. The results in Table~\ref{tab:split} suggest that lookup mainly benefits stems, intuition (via the \textbf{polygloss()} tool) helps predict grammatical labels, and their combination is the most effective on test. In particular, adding corpus lookups to PolyGloss-FT's input (RAG-PolyGloss-FT) reduces errors on stems but increases them on grammatical morphemes. This matches the observation that grammatical morphemes are often homographs: about three quarters of those in dev have several possible labels in the training data (Table~\ref{tab:knowledge}, bottom), compared to under half of stems, so their labels are harder to determine with lookups. On these ambiguous forms, PolyGloss-FT is more accurate than the agent on dev (.863 vs.\ .831), while the two are about equal on forms with a single label.

\paragraph{Seen vs.\ unseen glosses.} Lookup is by nature limited to items seen in the training data, while intuition-based prediction (e.g., \textbf{polygloss()}) may still guess plausible glosses. As seen in Table~\ref{tab:knowledge} (top), the accuracy of both our agent and PolyGloss-FT on stems drops by 20--30 points when a gloss is unseen but one of its words occurs verbatim in the translation, and by another 40--50 points when none does. This is consistent with the agent's difficulty with Gitksan, which has the smallest training corpus in \texttt{existing\_set} and a large proportion of unseen glosses (26\% of its dev morphemes). In such low-data regimes, systems probably need external sources of information, such as existing dictionaries, to produce usable outputs.

\subsection{Types of remaining errors}
\label{sec:errors}
\begin{table}[t]\centering\small
{\setlength{\tabcolsep}{4pt}\begin{tabularx}{\columnwidth}{@{}>{\raggedright\arraybackslash}Xr@{}}
\toprule
Error type and example (gold vs.\ predicted) & Share \\
\midrule
Number of morphemes differs & 40\% \\
\quad{\footnotesize\itshape Natugu \g{leave} vs.\ \g{go-GDIR.OUT}} & \\
Training favors prediction, ties, or variant label & 21\% \\
\quad{\footnotesize\itshape Nyangbo `underneath' vs.\ `down' (training: 4 / 6)} & \\
Unseen word, its morphemes known & 15\% \\
\quad{\footnotesize\itshape Nyangbo \g{be-be-bhui}: \g{FUT} vs.\ \g{VENITIVE}} & \\
Unseen morpheme, gloss not in translation & 13\% \\
\quad{\footnotesize\itshape Nyangbo `alcoholic beverage' vs.\ `old person'} & \\
Unseen stem, gloss in translation & 5\% \\
\quad{\footnotesize\itshape Gitksan `fly' vs.\ `make.noise'} & \\
Other mistake on a word seen in training & 7\% \\
\bottomrule
\end{tabularx}}
\caption{The agent's dev errors by type, as a percentage of its 848 morpheme errors (rounded).}
\label{tab:budget}
\end{table}

Table~\ref{tab:budget} sorts the agent's dev errors by type. The largest group (40\%) are words where the predicted number of morphemes differs from the gold, so better segmentation is the clearest way to improve. In another 21\%, the training data glosses the same word with the predicted gloss at least as often as with the gold one, or the two are variants of the same label (determined heuristically; see Appendix~\ref{app:submitted}). The rest are mostly unseen words or morphemes (33\%); only 7\% are other mistakes on words seen in training.

\paragraph{Ambiguous grammatical morphemes.} A frequent error is a form with several grammatical meanings: Nyangbo \g{a-} (\textsc{cm/am/3sg}), Gitksan \g{-t} (3/3.I/3.II), Lezgi \g{-на} (\textsc{aor/aoc}). Choosing the right label depends on grammatical patterns that the LLM and the fine-tuned glosser may not have fully learned. Agent tools aimed at these errors (a per-form classifier, stem affix profiles, an LLM-written glossing guide) did not help (Appendix~\ref{app:negative}).

\subsection{Linguistic error analysis}
\label{sec:expert}
One of the authors, a linguist with a background in typology and particular knowledge of Lezgi grammar, examined recurring errors in the agent's dev output and in the gold. We summarize the main findings here; Appendix~\ref{sec:bylang} gives details for each language.

\paragraph{Errors in the gold.} Some gold glosses are wrong or inconsistent. In Lezgi, the gold glosses the present-tense copula \g{я} `is' as `was', and the agent mostly repeats this error. The gold also analyzes \g{вучиз} `why' as \g{вуч-з} what-\textsc{dat}, which reflects the origin of the word but is incorrect for the modern language, where the dative of `what' is \g{кквез}. In Ainu, the gold gloss of \g{kamuy'-or-o-itak} leaves out the stem \g{itak} `speak', which the agent glosses correctly. The Nyangbo training data glosses \g{shú} `skin' as \g{skin} 19 times and as \g{skiN} 10 times, and MER counts a mismatch between the two as an error. A correct gloss can therefore count as an error, and a system trained on such data learns its mistakes.

\paragraph{Homophonous suffixes.} The Lezgi suffix \g{-ди} can mark an oblique stem (\textsc{obl}), the ergative or the directive. Compared with a manual annotation, oblique stems are labeled \textsc{obl} in only 40\% of cases in the gold and 34\% in the agent's output, and about a third are labeled as directive in both. A linguist can tell the two apart by position: \textsc{obl} precedes another case suffix, while the directive follows one. Both the gold and the agent also add \g{-ди} to words that do not contain it.

\paragraph{Missed morphemes.} In Gitksan, the agent finds the passive suffix \g{-(t)xw} in only 2 of 10 cases, and missing it can change the whole word: \g{eat.PL-PASS-CN} is glossed as \g{reach-CN}. In Natugu, it finds only 5 of 10 instances of a zero suffix (\g{-∅}), which is not visible in the input.

\section{Conclusion}
Documentary linguists combine intuition for a language with lookup in its documentation. We adopt the same approach with an LLM agent that uses tools. For intuition, it calls a fine-tuned sequence-to-sequence glosser (PolyGloss-FT), and for lookup, it searches the training corpus with string matching and learned morpheme retrieval (CWoMP). On the \texttt{existing\_set} test data, the agent makes fewer errors than all of our baselines (Table~\ref{tab:compact}), and fewer than PolyGloss-FT on all five languages, showing the benefit of combining both strategies.

For the other two tracks, whose languages mostly lack training data, we use single-prompt RAG, which makes far fewer errors than the organizers' baseline on Tsou, Amis and Mukri. Our analysis shows that corpus search mainly improves the glosses of stems, while fine-tuning a sequence-to-sequence glosser improves grammatical labels, which depend on patterns over many examples. A linguist's analysis also shows that some gold glosses are themselves wrong or inconsistent, so a correct prediction can count as an error.

Future work could address the remaining errors, particularly for the lowest-resource languages like Gitksan, by giving the agent access to external resources like dictionaries and grammars.

\section*{Limitations}
Because our agent is nondeterministic, results and scores may vary slightly between runs. We chose the main \texttt{existing\_set} run among our five uploads after seeing their test scores; choosing on dev would have selected a combination of the agent and PolyGloss-FT, which scores .224 on test (Appendix~\ref{app:submitted}). Dev sets are small (Table~\ref{tab:data}), which limits the reliability of the dev-based parts of our analysis (\S\ref{sec:analysis}). The agent is much slower than methods such as PolyGloss and CWoMP since it runs a local LLM and makes many tool calls per sentence. In the RAG-LLM setting, grammar sheets were written by closed LLMs without manual review.

\bibliography{refs}

\appendix
\section{System details and examples}
\label{app:systems}
\paragraph{Retrievers.} The string retriever returns a word's attested analyses with counts or, for unattested words, the analyses of the most similar training words by character 2--4-gram overlap. The learned retriever is the retrieval component of CWoMP: an encoder (LaBSE) fine-tuned so that a word in context is close to the entries of its morphemes. It is trained separately for each language on its training set, and for unseen words it tends to return the word's parts.

\paragraph{Training and inference.} PolyGloss-FT is released PolyGloss (ByT5-large) that we fine-tuned for one epoch on the five training sets together, giving a single model for all five languages (Gitksan upsampled 8$\times$, Lezgi and Natugu 2$\times$; learning rate $5\cdot10^{-5}$, batch size 16); more epochs did not help on dev. The agent and RAG-LLM run Qwen3.8-27B (FP8) with vLLM on one H100 GPU. The agent made 16--43 tool calls per sentence on average, depending on the language, and 62\% of test sentences reached the six-round limit (\S\ref{sec:agent}); it glossed the 1,025 test sentences in about 1.5 hours, with up to 128 sentences processed in parallel.

\paragraph{RAG-PolyGloss-FT.} One epoch of fine-tuning of released PolyGloss on the five training sets, with lookups appended to the input:
\begin{Verbatim}[fontsize=\scriptsize, frame=single]
Text in Ainu: pon muneukaomap an wa oro ta ,
Translation in English: But there was a small grass hut,
Lexicon lookups:
pon: be.small(pon); be.young(pon)
muneukaomap: ~ aomap=4.A=cherish;
  aukaomare=4.A=REC-top-enter-CAUS
an: exist.SG(an); exist.SG(an.")
oro: place-POSS(or-o); place-POSS-(or-o)
\end{Verbatim}
Attested words list their two most frequent analyses; unattested words (\texttt{\textasciitilde}) list the glosses of similar words. Lookups for a training sentence exclude its own fifth of the training data, so that the model also sees unattested words during training.

\paragraph{Agent.} Over several rounds the LLM may call \texttt{lookup\_word(word)} (string retriever), \texttt{cwomp(word)} (entries from the learned retriever, and the three best full analyses that CWoMP builds from such entries), \texttt{lookup\_morpheme(form)}, \texttt{lookup\_gloss(label)}, \texttt{lookup\_examples(string)} (concordance) and \texttt{polygloss()} (PolyGloss-FT's three best analyses as hypotheses). Its five example sentences are the training sentences with the highest cosine similarity to the input over character 2--4-gram TF-IDF vectors. Figure~\ref{fig:agentprompt} shows its instructions; \S\ref{sec:agent} shows a trace. A rule-based step then removes the space after Ainu proclitics in its output (\g{ci= ki} $\rightarrow$ \g{ci=ki}).
\begin{figure}[t]
\begin{Verbatim}[fontsize=\scriptsize, frame=single]
SYSTEM
You are an expert field linguist producing interlinear
glossed text for Lezgi, following exactly the
conventions of one specific corpus. You do not know this
language's morphemes from memory, so look them up with
the tools below instead of guessing. Investigate every
word you are not certain about.
Tools (write one call per line, exactly as
`CALL tool("argument")`; you may write several calls in
one turn, then stop and wait for RESULTS):
- lookup_word("word"): how this exact word is segmented
  and glossed in the corpus (with counts); if unattested,
  the most similar corpus words and their analyses.
- cwomp("word"): a trained morpheme retriever [...]
- lookup_morpheme("form") / lookup_gloss("text") /
  lookup_examples("text") / polygloss("sentence") [...]
When you are done, write exactly:
FINAL
Segmentation: <one segmented form per word, 3 items>
Gloss: <one gloss per word, 3 items, morpheme glosses
joined by - or = matching the segmentation>
Use the corpus's grammatical labels exactly as attested.
For a stem that is not attested anywhere, gloss it with
a short English word suggested by the translation.

USER
Some corpus examples (for format and conventions):
[5 retrieved training sentences, fully glossed]
Target sentence (3 words, punctuation ignored):
Зун | фенавай | Дербентдиз
Text: Зун фенавай Дербентдиз
Translation: I had gone to Derbent
\end{Verbatim}
\caption{The agent's instructions (abridged; wording verbatim except tool names, as in \S\ref{sec:agent}). Tool calls and results are then appended turn by turn (Figure~\ref{fig:trace}).}
\label{fig:agentprompt}
\end{figure}

\paragraph{RAG-LLM.} Figure~\ref{fig:sys2prompt} shows an abridged prompt. Dev scores for the languages without training data are leave-one-out: the examples come from the other dev sentences, so the target sentence's gloss is never among them; its neighbouring sentences appear unglossed. Postprocessing strips punctuation attached to glosses and normalizes the case of grammatical labels to those in the language's dev data (e.g.\ Nom $\rightarrow$ NOM).
\begin{figure}[t]
\begin{Verbatim}[fontsize=\scriptsize, frame=single]
You are an expert field linguist. Produce interlinear
glossed text for a sentence in Amis, following exactly
the segmentation and glossing conventions of the corpus
examples below [...]
Glossing conventions for this corpus:
Amis glossing reference sheet [...]
1. MORPHEME INVENTORY
Verbal prefixes (word-initial):
- mi- = AF (agentive, transitive/dynamic) [...]
Corpus examples:
Text: maduka' ku, wa'ay ningra._
Segmentation: ma-duka' ku, wa'ay ningra._
Gloss: AF-hurt NOM foot 3SG.GEN
Translation: His foot was wounded.
[9 more glossed dev sentences]
Attested analyses of the words in the target sentence
(from the corpus):
haci: haci = fruit (x2)
lituday: [unattested] similar words -> malaramuday:
 mala-ramud-ay = Rec-spouse-AY; [...]
Neighbouring sentences of the same story (unglossed,
for context only): [...]
Now analyze the target sentence. It has 11 words [...]
Text: e,_ a, ira ku mi, e lituday tu, haci nu lusay,
Translation: There was a person who was plucking fruit.
\end{Verbatim}
\caption{A RAG-LLM prompt (Amis dev, abridged; wording verbatim).}
\label{fig:sys2prompt}
\end{figure}

\section{Errors by language}
\label{sec:bylang}
We now look in detail at recurring errors in Lezgi and Gitksan, which one of the authors, a linguist, examined in the most detail. For each error we say whether it is in the agent's output, in the gold, or in both.

\subsection{Lezgi}
\label{sec:lezgi}
\paragraph{Glosses that are wrong in the gold.} Both the gold and the agent's output gloss \g{я} as `was'. This is incorrect: \g{я} is the present-tense existential copula `is'; the past-tense copula is \g{тир}, also glossed (correctly) as `was'. The gold segments and glosses {\g{вучиз}} `why' as \g{вуч-з} what-\textsc{dat}. This gloss is etymological but synchronically incorrect: in the modern language, what-\textsc{dat} is \g{кквез}, formed from a suppletive stem, and is distinct from \g{вучиз} `why' \citep{haspelmath2011lezgi}. The agent's output goes one step further, \g{вуч-ди-з} what-\textsc{erg-dat}: it inserts an oblique stem formative \g{-ди}, glossed \textsc{erg}, which occurs on many nouns but not on interrogatives. This is clearly a generalization from nouns, where cases like the dative are built on top of the ergative, which serves as an oblique stem extension. The gold also conflates these forms. We discuss this in some detail below, because it is a good test case for classifying the kinds of errors we found and for suggesting ways to mitigate them.

\begin{table}[t]\centering\small
\begin{tabular}{@{}lccc@{}}
\toprule
Labeling & Manual & Gold & Predicted \\
\midrule
\textsc{obl} as \textsc{obl} & $35$ & $10+4$ & $9+3$\\
\textsc{erg} as \textsc{erg} & $4$ & $2+1$ & $2$\\
\textsc{iness} as \textsc{iness} & $5$ & $2+3$ & $3+2$\\
\midrule
\textsc{obl} as \textsc{erg} & n/a & $3+2$ & $5+2$\\
\textsc{erg} as \textsc{obl} & n/a & $0$ & $1$\\
\textsc{obl} as \textsc{dir} & n/a & $11$ & $12$\\
\textsc{obl} as \textsc{iness} & n/a & $2+3$ & $2+2$\\
\textsc{erg} as \textsc{dir} & n/a & $1$ & $1$ \\
\midrule
hallucinated \g{-ди} & n/a & 14 (+ 2) & 10 (+ 3) \\
\bottomrule
\end{tabular}
    \caption{Misclassification counts of the Lezgi \textsc{obl/erg/iness/dir} morpheme \gf{-ди} on nominals by the gold standard and our prediction. Separated (by `+') are counts where the label is as indicated, but there was some additional problem in segmentation, e.g., syllable repetition or replacement of one allomorph by another. The instances of hallucinated \gf{-ди} in segmentation are noted in a separate row. (``n/a'' means that there is negligible chance of misclassification because it was done manually by one of the authors, who is familiar with Lezgi grammar.)}
    \label{tab:obl_misclass}
\end{table}

\paragraph{The oblique stem \g{-ди}.} Neither the gold nor the agent's output gets the distinctions between the homophonous suffixes \g{-ди} right most of the time. Table \ref{tab:obl_misclass} compares the segmentation and glossing of \gf{-ди} and other oblique extensions in the gold and in the agent's output with a manual segmentation and glossing by one of the authors, who is familiar with Lezgi grammar. We only consider nouns and leave out case marking on pronominals, whose distribution in the grammar is different (e.g., locational case-marking is pragmatically unlikely). The \textsc{obl} stem extension is homophonous with the \textsc{erg} suffix for all nouns. It is most commonly \gf{-ди}, but a number of allomorphs occur as well \citep{ggmt2009lezgi}. In our data, \gf{-е, -и, -а, -ре} are attested, but only once or twice each, so we do not give them separate rows. Even when these allomorphs were correctly identified, both the gold and the agent's output also added a spurious \gf{-ди} in segmentation.\footnote{There are other problems with the gold standard for Lezgi, which we do not list here.} The \textsc{dir} suffix is also \gf{-ди}, and so is homophonous with the most common \textsc{erg} suffix, but not with its allomorphs. The \textsc{iness} is more complicated, coinciding with the \textsc{erg} for some nouns, but for most nouns, instead, being marked by a lowered vowel.

To a human linguist, \textsc{obl} and \textsc{dir} are easy to tell apart, because they have distinct distributions: \textsc{obl} must precede another case marker (like \textsc{dat} or one of the essive cases), and \textsc{dir} must follow one of the essive suffixes. \textsc{erg} and \textsc{iness}, when they coincide, are harder to disambiguate through morphological cues alone (though they are syntactically different).

As Table~\ref{tab:obl_misclass} shows, the oblique extension (expectedly) is the most frequent of these in the data, but it is glossed as such in only 40\% of cases in the gold and 34\% in the agent's output. No clear instance of the directive suffix occurs, though other things are misglossed as \textsc{dir} frequently enough (31\% and 34\% of all actual obliques, respectively, by the gold and the agent). Both the gold and the agent's output also add a spurious \g{-ди} to a number of words, regardless of how it is glossed. These cases are counted in the last line of Table~\ref{tab:obl_misclass}, where the counts in parentheses are for pronominal forms (otherwise excluded from our counts, as their inflection differs from that of nouns).

\paragraph{Extra morphemes.} In a number of cases a grammatical morpheme is hallucinated, both in the agent's output and in the gold, giving complex forms that can be grammatically implausible. Table~\ref{tab:bad_gloss} shows two instructive cases. In \g{кӏанивилиз}, the agent finds the nominalizer (\textsc{ness}), which the gold replaces with a spurious plural, but it also adds a spurious \g{-ди} after the stem. In \g{мерекадилай}, the gold's segmentation repeats the grammatical morphemes, while the agent segments the word correctly but mislabels all three suffixes.

\begin{table}[t]\centering\small
\setlength{\tabcolsep}{2pt}
\begin{tabular}{@{}lll@{}}
\toprule
Form & \g{кӏанивилиз} & \g{мерекадилай} \\
\midrule
Manual & \g{кӏанивал-и-з} & \g{мерека-ди-л-ай} \\
 & love-\textsc{obl-dat}$^a$ & event(?)$^b$-\textsc{obl-super-el} \\[2pt]
Gold & \g{кӀани-ар-ди-з} & \g{мерекадилай-ди-л-ай} \\
 & love-\textsc{pl-erg-dat} & event.from-\textsc{obl-super-el} \\[2pt]
Predicted & \g{кани-ди-вил-ди-з} & \g{мерека-ди-ла-й} \\
 & dear-\textsc{erg-ness-erg-dat} & event-\textsc{erg-temp-aop} \\
\bottomrule
\end{tabular}
    \caption{Two examples of errors generated in automated glossing. $^a$More explicitly \g{кӏани-вал-и-з} desire-ness-\textsc{obl-dat}. $^b$We could not find this word in our Lezgi dictionary, but the translation in the dataset suggests a place for an event; we presume a loanword from Arabic \textit{maʿraka} `arena'.}
    \label{tab:bad_gloss}
\end{table}

\paragraph{What would help.} Ambiguous grammatical morphemes like these, including the ones in \S\ref{sec:errors}, need more context for an LLM to gloss them correctly. Features beyond morphology, such as animacy encoded in the lexicon, could help models distinguish \textsc{erg} from \textsc{iness}. This could be tested on other Nakh-Daghestanian languages.

\subsection{Gitksan}
\label{sec:gitksan}
The syllable \g{wil-} is most commonly glossed \textsc{comp} and \textsc{lvb} in a few cases by both the gold standard and in our predictions. Of the $7$ instances where the gold has \textsc{lvb}, the agent gets $5$ (the other two are glossed \textsc{comp} and \textsc{manr}), and it has one extra \textsc{lvb} for a different morpheme (the locative \g{g̱aʼa}). In all $19$ instances of \textsc{comp}, the two agree. However, a number of instances of \g{wil-} were the lexical verb `do' (by our rough count $2$ certain cases and may be a couple more, but we have not manually glossed all the sentences for an exact count), and that has never been identified in glossing by either the gold or the agent.

The agent's output frequently misses the passive \g{-(t)xw} \citep{rigsby1986gitksan, hunt1993gitksan}, which we attribute to its low frequency in training. The agent finds the passive in only $2$ of the $10$ instances in the gold, both in the same word form. In some cases, missing the passive\footnote{In this example, the morpheme is not really functioning as a passive, though passivization is one of its uses. \citet{forbes2018gitksan} glosses it either \textsc{intr} or \textsc{pass} on a case-by-case basis. In the closely related Nis\g{g̱}a\g{ʼ}a, \citet{tarpent1987nisgha} calls its cognate \g{-(t)kʷ} ``the Indefinite Medial suffix'', which has a ``productive Passive meaning''.} leads to interpreting a completely different word: the gold gloss \g{tx̲ook̲-xw-hl} `eat\textsc{.pl-pass-cn}' is read by the agent as `reach\textsc{-cn}'. The allomorph\footnote{\citet{hunt1993gitksan} has an example where \g{-xʷ} and \g{-s} both occur concatenated in a single word-form implying they may not be the same morpheme even if mostly allomorphically distributed, but more research is needed on that.} \g{-s} occurs once in the gold gloss, and the agent misses it. There are also a few lexical differences in glosses, such as `true' versus `really', that count as errors in the scores but are inconsequential linguistically.

\subsection{Other languages}
\label{sec:otherlangs}
In Natügu, gold and our agentic prediction mostly agree, and disagreements are mostly minor, e.g., whether to gloss a form as `leave' or segment it as `go-\textsc{gdir.out}', or a translation choice between `moon' and `month'. The main consistent difference between the two is that gold segments out a zero morpheme \g{-∅} glossed \textsc{3minIs}, which the agent outputs in only $5$ of $10$ cases (and once where the gold has none). There is also some confusion between the homophonous morphemes \textsc{appl} and \textsc{nmlz} \citep{boerger2022natugu} in both gold and the predictions, but without expert knowledge of the language, we cannot offer a human-analyzed breakdown of misclassification like Table \ref{tab:obl_misclass}.

For the Nyangbo sentences, without translations given, and no independent knowledge of the language on our part, we cannot judge the gold glosses, only the performance of our predictions against it. Overall, we see strong agreement between the two. Most incongruences have arisen in the glossing of homophonous morphemes, e.g., \textsc{1.pl}-subject agreement and the \g{ba}-class agreement-marker \citep{mercy2013tafi}, or the future and the ventive. We also see lexical differences in translation, like `grave' in gold versus `cloth' of the agent, likely owing to seeing a new word not encountered in training, and then choosing an arbitrary translation by some mechanism.

The glossing and segmentation of Ainu in our predictions are quite accurate to the gold standard, contrasting again in lexical choices in a few places, like `pray' versus `pray.gods'. In some cases, our predictions are better,\footnote{We make these judgments through the various chapters in \citet{bugaeva2022ainu}.} e.g., the form \g{kamuy'-or-o-itak} which the agent glosses `\textsc{ni.}god-place-at.\textsc{appl}-speak' against incorrect `\textsc{ni.}god-place-\textsc{poss}-at.\textsc{appl}' in gold. While there are a number of other minor discrepancies between the two in gloss-labels, there doesn't appear to be any repeating pattern of mistakes.

\section{Submitted runs}
\label{app:submitted}
\begin{table*}[t]\centering\small
\begin{tabularx}{\textwidth}{@{}l>{\raggedright\arraybackslash}Xrrr@{}}
\toprule
Track & Run & CodaBench ID & Dev & Test \\
\midrule
\texttt{existing\_set} & \textbf{Agent} & 1083511 & .171 & .201 \\
& Consensus over all systems, including the agent & 1083505 & .163 & .212 \\
& Consensus over all systems except the agent & 1083509 & .165 & .217 \\
& Stem combination: the agent's stem glosses, PolyGloss-FT's segmentation and grammatical labels & 1083028 & .162 & .224 \\
& RAG-PolyGloss-FT & 1083515 & .172 & .241 \\
\midrule
\texttt{new\_set} & \textbf{RAG-LLM} & 1096075 & .386 & .464 \\
& Earlier runs, mixing different approaches across languages & 1084718--1087306 & & .522--.447 \\
\midrule
\texttt{surprise} & \textbf{RAG-LLM} & 1096084 & .770 & .578 \\
\bottomrule
\end{tabularx}
\caption{All uploaded runs; primary runs in bold. Test = official MER, averaged over languages.}
\label{tab:submitted}
\end{table*}

\begin{table}[t]\centering\small
{\setlength{\tabcolsep}{4pt}\begin{tabular}{@{}lrrrrrr@{}}
\toprule
System & Git & Lez & Ntu & Nyb & Ain & Mean \\
\midrule
PolyGloss & .324 & .288 & .145 & .192 & .286 & .247 \\
PolyGloss-FT & .249 & .260 & .084 & .183 & .123 & .180 \\
CWoMP & .635 & .337 & .161 & .229 & .294 & .331 \\
RAG-PolyGloss-FT & .276 & \textbf{.236} & .081 & .168 & \textbf{.100} & .172 \\
\midrule
Agent & \textbf{.248} & .243 & \textbf{.071} & \textbf{.166} & .126 & \textbf{.171} \\
\quad lookup only & .438 & .266 & .111 & .210 & .208 & .247 \\
\bottomrule
\end{tabular}}
\caption{\texttt{existing\_set} dev MER ($\downarrow$) per language. Best per column in \textbf{bold}.}
\label{tab:devlang}
\end{table}

\begin{table}[t]\centering\small
\begin{tabular}{@{}lrcc@{}}
\toprule
Language & Dev sentences & PolyGloss & RAG-LLM \\
\midrule
\multicolumn{4}{@{}l}{\textit{\texttt{new\_set}}} \\
Japhug & 720 & \textbf{.143} & .188 \\
Tsou & 18 & .955 & \textbf{.333} \\
Amis & 10 & .800 & \textbf{.222} \\
Even & 2 & \textbf{.701} & .778 \\
Mukri & 2 & .767 & \textbf{.408} \\
\midrule
\multicolumn{4}{@{}l}{\textit{\texttt{surprise}}} \\
Sakha & 2 & -- & .655 \\
Shughni & 2 & -- & .885 \\
\bottomrule
\end{tabular}
\caption{Dev MER ($\downarrow$) on \texttt{new\_set} and \texttt{surprise} (RAG-LLM: leave-one-out, except for Japhug). Best per language in \textbf{bold}. PolyGloss is the released model; its training data include most of the Japhug dev sentences.}
\label{tab:newsetdev}
\end{table}

Table~\ref{tab:submitted} lists every run we uploaded, and Tables~\ref{tab:devlang} and~\ref{tab:newsetdev} give dev scores per language. Systems marked $^\dagger$ in Table~\ref{tab:compact} were not uploaded. We scored them with the official scorer against test gold rebuilt from the public SIGMORPHON 2023 and PolyGloss data, which reproduces the official scores of our uploaded runs within .001. Consensus runs pick, for each sentence, the system output that agrees most with the others. The stem combination keeps PolyGloss-FT's segmentation and grammatical labels and takes the agent's gloss at stem positions when both give a word the same number of morphemes. Both combinations were better than the agent on dev but not on test.

The official MER ignores word boundaries: a morpheme attached to the wrong word costs nothing. Counting boundaries raises the agent's Ainu test MER from .076 to .098 and barely changes the other systems.

\paragraph{Error types.} For Table~\ref{tab:budget}, we compare predicted and gold glosses in words where both have the same number of morphemes. The 21\% group (179 of 848 errors) contains three cases: the training data gives the same word the predicted gloss at least as often as the gold one (157 errors); the two glosses differ only in case, punctuation or spelling, using a short list of spelling variants compiled by an LLM (14); or one grammatical label contains all features of the other, as in \g{3} vs.\ \g{3.II}, unless they differ in number (8). This heuristic ignores context, so some of these errors could be avoided by using the rest of the sentence.

\section{What did not help}
\label{app:negative}
\begin{table}[t]\centering\small
\begin{tabularx}{\columnwidth}{@{}>{\raggedright\arraybackslash}X>{\raggedright\arraybackslash}p{0.42\columnwidth}@{}}
\toprule
Idea & Outcome (dev MER) \\
\midrule
\multicolumn{2}{@{}l}{\textit{Agent}} \\
Extra tools (token neighbors, classifier, stem profile) & within noise \\
LLM-written glossing guide & .177 vs .171 \\
LLM-written label explanations & .176 vs .171 \\
PolyGloss-FT output as a draft to edit & .184 vs .171 \\
Thinking mode & 6$\times$ slower, no better \\
\midrule
\multicolumn{2}{@{}l}{\textit{RAG-LLM}} \\
Thinking mode (32k tokens) & mixed: Tsou .373 vs .302, Amis .223 vs .231 \\
\bottomrule
\end{tabularx}
\caption{Changes that did not help, compared with our final systems.}
\label{tab:negative}
\end{table}
Table~\ref{tab:negative} lists changes to our systems that did not consistently improve them on dev.

\section{Data and licenses}
\label{app:licenses}
\paragraph{Glossed data.} For \texttt{existing\_set}, every system uses only the shared-task training data, which comes from the SIGMORPHON 2023 shared task \citep{ginn2023findings} for Gitksan, Lezgi, Natugu and Nyangbo and from the Glossed Audio Corpus of Ainu Folklore \citep{nakagawa2024ainu} for Ainu, plus the released PolyGloss model \citep{ginn2026massively}. All retrieval (the agent's tools, the lookups of RAG-PolyGloss-FT and CWoMP's lexicon) searches the training split only; dev is used only to choose systems and settings. For \texttt{new\_set} and \texttt{surprise}, RAG-LLM's examples are the released dev sentences of the language (for Japhug, the 20 training sentences most similar to the input by character 2--4-gram TF-IDF), and its word analyses come from the shared-task data and the two glossed corpora the task allows, GlossLM \citep{ginn2024glosslm} and PolyGloss; for Even and Mukri, analyses from related languages are marked in the prompt as hints only. Dev scores for the languages with only a dev set are leave-one-out: a sentence is never shown as its own example.

\paragraph{Licenses.} According to their Hugging Face cards, the GlossLM corpus, Qwen3.8-27B (and its FP8 version) and LaBSE, the encoder of CWoMP's retriever, are released under Apache~2.0. The Hugging Face pages of the PolyGloss corpus and of the released PolyGloss model (\texttt{lecslab/\allowbreak polygloss-byt5-\allowbreak interleaved-\allowbreak 2025-12-28}) list no license; the shared task names the PolyGloss corpus as an allowed resource. We use all of them for research only.

\paragraph{Grammar sheets.} The RAG-LLM grammar sheets are our only use of closed models. Claude Opus wrote the sheets for Tsou and Amis from the text of Wikipedia and Zeitoun's description of Formosan morphology \citep{zeitoun2024morphology}, and for Even and Mukri from its own knowledge of the grammars of \citet{malchukov1995even} and \citet{opengin2016mukri}, without access to the books; GPT wrote the sheets for Japhug, Sakha and Shughni from its own knowledge. We instructed the models to include no example sentences, so no glossed data from these sources reaches the glossing model. We did not check the sheets against the sources.

\paragraph{Release.} We will release our code and prompts, except for the grammar sheets, which may contain errors since they were written by LLMs and not checked.

\section{Generative AI Disclosure}
Generative AI tools were used for writing and coding assistance and data analysis. Closed models were also used to write the RAG-LLM grammar sheets (Appendix~\ref{app:licenses}).

\end{document}